\def\preprintmode{1}
\documentclass{article}
\usepackage{microtype,graphicx,booktabs,amsmath,amssymb,amsthm}
\usepackage{tikz}
\usetikzlibrary{arrows.meta,shapes.geometric}
\usepackage{hyperref}
\ifdefined\preprintmode
\usepackage[preprint]{icml2027}
\usepackage{etoolbox}
\hypersetup{pdfsubject={Preprint on predictive matching for synthetic tabular generation}}
\makeatletter
\patchcmd{\printAffiliationsAndNotice}{%
      \ifdefined\icmlcorrespondingauthor@text
         { }Correspondence to: \icmlcorrespondingauthor@text.
      \else
        {\bf AUTHORERR: Missing \textbackslash{}icmlcorrespondingauthor.}
      \fi
}{}{}{\PackageError{tabjepa}{Could not suppress the correspondence line}{Check the ICML style.}}
\makeatother
\else
\usepackage{icml2027}
\fi

\definecolor{ink}{HTML}{1E3548}
\definecolor{teal}{HTML}{00766B}
\definecolor{amber}{HTML}{BD571F}
\definecolor{bluekey}{HTML}{365CA5}

\newtheorem{proposition}{Proposition}
\newcommand{\E}{\mathbb E}
\newcommand{\Var}{\operatorname{Var}}
\newcommand{\Cov}{\operatorname{Cov}}
\icmltitlerunning{TabJEPA: Learning Whom to Match for Synthetic Tabular Generation}
\begin{document}
\twocolumn[
\icmltitle{TabJEPA: Learning Whom to Match for Synthetic Tabular Generation}
\ifdefined\preprintmode
\begin{icmlauthorlist}
\icmlauthor{Hesam Fallahian}{ibhs}
\end{icmlauthorlist}
\icmlaffiliation{ibhs}{Insurance Institute for Business and Home Safety, Richburg, SC, USA}

\else
\begin{icmlauthorlist}
\icmlauthor{Anonymous Authors}{anon}
\end{icmlauthorlist}
\icmlaffiliation{anon}{Anonymous Institution}
\icmlcorrespondingauthor{Anonymous Author}{anon.email@domain.com}
\fi
\icmlkeywords{tabular synthesis, joint-embedding predictive architectures, predictive matching, synthetic data}
\vskip 0.3in
]
\printAffiliationsAndNotice{}
\begin{abstract}
Shuffling each column of a table preserves every histogram but breaks the relationships that make the data useful. Restoring these relationships requires recognizing that the similarity between two records depends on which field is being generated. We introduce TabJEPA, a joint-embedding predictive architecture for synthetic tabular generation that learns field-specific similarity through masked prediction. At each generation step, TabJEPA matches partially generated rows to training records using their predicted representations of the hidden field. A balanced assignment preserves the empirical distribution of each field block before perturbation and filtering. Across ten benchmarks against CTGAN, TabularARGN, and TabSyn, TabJEPA ranks first on seven datasets and second on three under a composite measure of marginal fidelity, association fidelity, detectability, and validity. A gradient-boosted detector achieves a mean absolute AUC gap from chance of 0.074 for TabJEPA, compared with 0.126 for TabSyn and 0.174 for linear predictive matching. In controlled assignment experiments, field-specific predictions reduce mean pairwise association error by 18.8\% relative to generic row embeddings from the same encoder.
\end{abstract}

\section{Introduction}

Consider a weather table with daily minimum and maximum temperatures, wind speed and precipitation. To synthesize a daily maximum, it matters whether the minimum was near freezing. To synthesize precipitation, even a close match on temperature may be a poor guide. A single measure of similarity between days forces a compromise. The appropriate question at each step is which records imply similar predictions \emph{for the field now being filled}.

This distinction becomes consequential for rare outcomes. A table of 50,000 transactions with a fraud rate of $0.2\%$ contains only about 100 positives. Even a modest error in the frequency or placement of those positives can change the analysis. There are two separate decisions here. How many positives should the generator allocate? Which combinations of transaction features should receive them?

TabJEPA separates the two decisions. Training records provide a finite collection of values, called donors. The generator constructs as many partial rows as there are donors and assigns each donor's value once at each step. A joint-embedding predictive architecture (JEPA) supplies the assignment criterion. Both sides of the assignment pass through the same masked predictor. The model can therefore compare a complete donor to an incomplete synthetic row without seeing the donor's answer. After pairing, it transfers the answer, reveals the new field and recomputes similarity for the next one.

This construction gives a specific role to representation learning. A constant key, a generic row embedding and a field prediction all preserve the same empirical block counts under a permutation. They differ in the dependence they induce between blocks. This observation leads to a controlled test of the representation that holds the assignment algorithm fixed.

We make three contributions. First, we develop a generator that uses field-specific latent predictions for balanced donor assignment and reuses the predictor for constrained completion. Second, we characterize the dependence retained by randomized assignment within matched groups and bound its cost relative to sorted matching for scalar predictions. Third, we evaluate the complete system against adversarial, autoregressive and diffusion generators and isolate the effect of the matching key in a separate experiment. The most consistent gains are in marginal fidelity and reduced distinguishability. Predictive utility depends on the task.

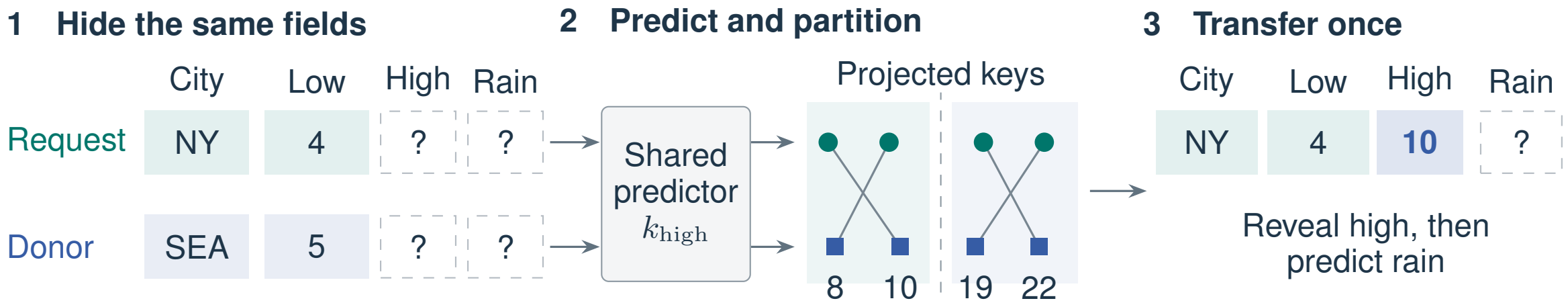
\begin{figure*}[t]
\centering
\begin{tikzpicture}[x=1cm,y=1cm,font=\small\sffamily,text=ink,arr/.style={-{Stealth[length=1.8mm]},semithick,ink!70}]
\node[anchor=west,font=\bfseries\sffamily\small] at (0,2.65) {1\quad Hide the same fields};
\node[anchor=west,font=\bfseries\sffamily\small] at (5.45,2.65) {2\quad Predict and partition};
\node[anchor=west,font=\bfseries\sffamily\small] at (11.2,2.65) {3\quad Transfer once};
\foreach \x/\lab in {2.0/City,3.18/Low,4.18/High,5.04/Rain}
 \node[font=\footnotesize\sffamily] at (\x,2.08) {\lab};
\foreach \y/\lab/\val/\tmp/\tintname in {1.48/Request/NY/4/teal,.45/Donor/SEA/5/bluekey}{
 \node[anchor=west,text=\tintname] at (0,\y) {\lab};
 \foreach \x/\v in {2/\val,3.18/\tmp}
  \node[fill=\tintname!11,minimum width=1.03cm,minimum height=0.63cm] at (\x,\y) {\v};
 \foreach \x in {4.18,5.04}
  \node[draw=ink!33,dashed,minimum width=.74cm,minimum height=.61cm] at (\x,\y) {?};
 \draw[arr] (5.48,\y)--(5.97,\y);
}
\node[draw=ink!50,rounded corners=2pt,fill=ink!5,align=center,minimum height=1.72cm] at (6.72,.97) {Shared\\predictor\\$k_{\rm high}$};
\foreach \y in {1.48,.45} \draw[arr] (7.46,\y)--(7.89,\y);
\fill[teal!7] (8.01,.09) rectangle (9.22,1.87);
\fill[bluekey!7] (9.44,.09) rectangle (10.68,1.87);
\draw[dashed,ink!50] (9.33,0)--(9.33,1.97);
\foreach \a/\b/\v in {8.22/8.93/10,8.82/8.29/8,9.75/10.30/22,10.35/9.67/19}{
 \draw[ink!60,semithick] (\a,1.48)--(\b,.45);
 \fill[teal] (\a,1.48) circle(2.7pt);
 \fill[bluekey] (\b-.085,.365) rectangle (\b+.085,.535);
 \node[font=\footnotesize\sffamily] at (\b,.05) {\v};
}
\node[font=\footnotesize\sffamily] at (9.33,2.13) {Projected keys};
\draw[arr] (10.8,1.0)--(11.36,1.0);
\foreach \x/\lab in {11.95/City,13.05/Low,14.05/High,15.05/Rain}
 \node[font=\footnotesize\sffamily] at (\x,2.08) {\lab};
\foreach \x/\v in {11.95/NY,13.05/4}
 \node[fill=teal!11,minimum width=1cm,minimum height=.63cm] at (\x,1.48) {\v};
\node[fill=bluekey!16,minimum width=.85cm,minimum height=.63cm,text=bluekey] at (14.05,1.48) {\textbf{10}};
\node[draw=ink!33,dashed,minimum width=.8cm,minimum height=.61cm] at (15.05,1.48) {?};
\node[align=center] at (13.52,.46) {Reveal high, then\\predict rain};
\end{tikzpicture}
\caption{One assignment step on an illustrative weather table. Circles are requests and squares are donors. The value below each square is hidden during prediction. A common rank cut gives each side two records per group. The leftmost request receives the value 10. Crossing lines illustrate randomization within a group. Dates and wind are omitted for clarity.}
\label{fig:mechanism}
\end{figure*}

\section{Related Work}

\paragraph{Predictive embeddings.}
I-JEPA learns to predict latent representations of unseen image regions \citep{assran}. T-JEPA adapts this task to tabular features for classification and regression \citep{tjepa}. Var-JEPA describes how to sample target values given observed features and evaluates its tabular variant, Var-T-JEPA, on downstream prediction and uncertainty estimation \citep{varjepa}. Neither study evaluates unconditional synthesis of complete tables. We therefore treat both models as architectural precedents and benchmark TabJEPA against established tabular generators. Other work studies joint latent and value prediction in tabular foundation models \citep{jeon} and image generation with a denoising JEPA \citep{djepa}. TabJEPA uses predicted embeddings to match partial records to donors at each synthesis step. The network needs no inverse mapping from the predicted embedding to a sampled value at inference.

\paragraph{Donor synthesis and permutations.}
Sequential synthesis by predictive mean matching selects observed values whose fitted means resemble those for the new records \citep{synthpop,pmm}. This is the closest statistical analogue of our approach. TabJEPA learns field queries jointly across masks and couples the choices for an entire batch. A multivariate key can in principle distinguish contexts with the same predicted mean but different patterns of missingness or spread. TabSDS uses rank-based shuffling for nonparametric synthesis \citep{tabsds}. Our assignments update after each block, conditional on the partial records already formed. Recursive point-cloud matching also has precedents in transport algorithms such as BSP-OT \citep{bsp}. We use a single randomized hierarchy with a minimum group size to retain local variation.

\paragraph{Neural synthesis.}
CTGAN addresses mixed types and imbalanced categories with conditional adversarial training \citep{ctgan}. TabularARGN learns autoregressive conditional distributions \citep{argn}. TabSyn learns a continuous representation with a variational autoencoder and fits a diffusion model in that space \citep{tabsyn}. TabJEPA also produces rows sequentially by field, but the unit of sampling is a collection of interdependent rows. A block assignment consumes a finite supply of observations, making exact proposal counts possible even for a rare category.

\section{Learning a Matching Rule}
\label{sec:learn}
Let $X=(x_i)_{i=1}^n$ denote training records with $p$ fields. A cell includes a typed value and a state, so a recorded absence differs from an artificial mask. An ordered partition $B_1,\ldots,B_T$ covers the fields. The first field $j_t$ of block $B_t$ serves as the query. The remaining fields, if any, must be deterministic functions of that field in the training data. For example, Adult's education category and numerical education code travel together. A partial record $q$ has a visible index set $V$, which may include observed missing states.

\subsection{A field-specific key}

Let $M_V$ replace values and states outside $V$ with a common artificial mask. A type-aware tokenizer and Transformer encoder $E_\theta$ produce context tokens. A predictor $P_\theta$ uses learned column queries to attend to this memory. Define
\begin{equation}
 k_{j,V}(x) = [P_\theta(E_\theta(M_V x))]_j\in\mathbb R^d.
 \label{eq:key}
\end{equation}
The same function maps $q$ and each $x_i$ to the two sets of points we wish to pair. Hidden tokens are excluded as attention keys in the context encoder and in cross-attention. With weights and $V$ fixed, changing a donor's hidden value or its missingness therefore leaves its key unchanged. The donor value can still affect training or determine eligibility under a hard rule.

This symmetry matters for sequential generation. A complete-row embedding can identify donors by the very outcome a partial row lacks. Conversely, a distance defined only by shared raw inputs must trade off every visible coordinate, regardless of its relevance to $j$. Equation~\ref{eq:key} compares what the two contexts imply about the same unknown. Figure~\ref{fig:mechanism} illustrates the operation.

\subsection{Training for the masks seen at generation}

Each token combines column, type, state and value embeddings. Numeric values use a scalar and a radial basis expansion of a fitted transform. Dates add weekly and annual phase features. Categorical values use embedding tables. An additive attention bias encodes sparse training-set associations and schema groups (Appendix~\ref{app:fit}).

For a mask $H=V^c$, a teacher encoder sees the complete record and supplies detached tokens $z_j$. Its parameters track the online encoder and tokenizer by exponential moving average. We minimize
\begin{align}
 L_{\rm pred}&=\frac{1}{|H|}\sum_{j\in H}
 \left(1-\cos(k_{j,V}(x),z_j)\right),\\
 L &= L_{\rm pred}+R_H(k)+R_H(z)+0.25R_{[p]}(h),
 \label{eq:loss}
\end{align}
where $h$ denotes clean online tokens. For a selected set $S$, $R_S$ sums the numeric and categorical reconstruction losses and half the missingness loss. The three paths share typed heads. Gradients through $R_H(z)$ update the heads only. Clean reconstruction trains the online encoder to retain distinctions among observed values. The teacher and reconstruction heads are discarded for synthesis.

With probability 0.30 we sample a cut uniformly among nonempty proper block prefixes, revealing all fields through the cut. The remaining masks include single fields, groups, rare categories, random subsets and empty contexts. Prefix training directly exposes the model to the information pattern at an assignment step. The other masks support queries that fix outcomes or skip intervening fields. We select weights by validation reconstruction using fixed masks and an all-hidden pass.

\section{Generating by Balanced Assignment}
\label{sec:assign}
\begin{algorithm}[t]
\caption{One unconditional TabJEPA batch}
\label{alg:batch}
\begin{algorithmic}[1]
\REQUIRE Donors $X$, frozen $k$, blocks $(B_t)_{t=1}^T$, leaf size $m$
\STATE Initialize $n$ empty rows $q_i$ and $V\gets\varnothing$
\FOR{$t=1,\ldots,T$}
  \IF{$V=\varnothing$}
    \STATE Draw a uniform permutation $\pi$ of $1,\ldots,n$
  \ELSE
    \STATE $u_i\gets k_{j_t,V}(q_i)$ and $v_i\gets k_{j_t,V}(x_i)$ for all $i$
    \IF{eligible final binary target}
       \STATE Apply the fitted scalar projection to $u$ and $v$
    \ENDIF
    \STATE Form balanced strata if a null rule applies
    \STATE $\pi\gets$ recursive pairing of $u,v$ within strata
  \ENDIF
  \STATE $q_{i,B_t}\gets x_{\pi(i),B_t}$ for all $i$, including states
  \STATE Smooth if $B_t$ is a singleton continuous field
  \STATE $V\gets V\cup B_t$
\ENDFOR
\STATE Decode, repair, and screen proposed rows
\STATE \textbf{return} accepted rows in request order
\end{algorithmic}
\end{algorithm}

\subsection{Pairing two clouds of predictions}
Algorithm~\ref{alg:batch} gives the sampling procedure.
Start with $n$ empty requests. Assign the first block by a uniformly random permutation. At each subsequent block, compute query keys $u_i=k_{j_t,V}(q_i)$ and donor keys $v_i=k_{j_t,V}(x_i)$, with $V=\bigcup_{s<t}B_s$. We seek a random bijection $\pi$ that keeps paired keys close. This allows near-equivalent donors to exchange values while preventing a few central donors from supplying many requests.

At a node with $s$ points on each side, center the pooled keys. Estimate a direction of maximal variance with three power iterations initialized by the longest centered vector. Project both groups onto the direction and sort them separately, breaking ties by randomized input order. Let $a_i,b_i$ denote their ordered projections. With minimum group size $m$, take $l=\max(m,\lfloor s/4\rfloor)$ and choose
\begin{equation}
 r\in\arg\max_{l\le i\le s-l}
 \min\{a_{i+1}-a_i,\ b_{i+1}-b_i\}.
 \label{eq:gap}
\end{equation}
A gap common to both clouds indicates a possible separation without splitting a dense region on either side. If the best gap is at most $10^{-8}$, use the middle rank. Recurse on the two lower groups together and the two upper groups together. Stop when $s<2m$ or the direction degenerates and draw a uniform permutation within that leaf.

A split uses the same \emph{rank} on both sides even when score distributions differ. As a result, a child never runs short of donors. When a rule requires a missing value exactly for a known subset of requests and the counts agree, the matcher can first partition by this requirement. Each stratum then follows the same procedure.

\paragraph{Binary outcomes.}
For a sole, fully observed binary target in a singleton final block, we fit a class-balanced logistic regression to the donors' target-masked keys and labels. We pass its scalar decision scores on requests and donors to the same partitioner. This supervised step chooses a direction in prediction space. The final label comes from a donor, with no probability threshold or independent Bernoulli draw. All six classification runs use this variant. The four regression runs use vector keys throughout.

\subsection{From assignments to output rows}
Copy the block and its natural missing states from $x_{\pi(i)}$ to $q_i$. For a singleton continuous field, separately sort the $s$ observed values of each sign in encoded space relative to encoded zero. Perturb each zero-based rank by uniform noise on $[-\sqrt{s},\sqrt{s}]$, reflect at the endpoints, and interpolate between adjacent order statistics. Zeros stay fixed. This operation can produce intermediate values and changes the empirical distribution. The next step sees the perturbed values.

After the last block the system decodes values, applies declared repairs to mutable cells, rejects remaining hard violations and screens out complete training-row matches. It takes the requested number in accepted order and starts another batch if needed. These operations distinguish the full proposal from the returned sample.

\subsection{What random matching preserves}
\label{sec:theory}
\begin{proposition}[Conservation and dependence]
Before perturbation and filtering, every assigned block has the donor empirical distribution, including joint missingness. Fix a step and condition on its partition, before any assignment adjustments. Let $a_i$ be a scalar function of request context and $b_i$ a scalar function of the donor block. For leaf $g$ with size $s_g$, write $\bar a_g,\bar b_g$ for the corresponding means and $S^2_{a,g},S^2_{b,g}$ for variances with denominator $s_g$. For independent uniform leaf permutations, the cross-moment $C=n^{-1}\sum_i a_i b_{\pi(i)}$ satisfies
\begin{align}
 \E C &= \sum_g (s_g/n)\bar a_g\bar b_g,\\
 \Var C &= \frac{1}{n^2}\sum_{g:s_g>1}
 \frac{s_g^2}{s_g-1}S^2_{a,g}S^2_{b,g}.
 \label{eq:variance}
\end{align}
\end{proposition}
The proof is in Appendix~\ref{app:proof}. The expected covariance is precisely the covariance of the leaf means, weighted by leaf size. A single flat leaf destroys it in expectation. A partition that separates contexts but fails to separate the donor outcomes can do the same. This gives a reason to evaluate keys on dependence recovery even when their marginal counts are identical.

\begin{proposition}[Scalar matching cost]
For one unconstrained scalar assignment, let $C_2$ be the mean squared key distance and $C_2^*$ its minimum over permutations. Let $R_{u,g},R_{v,g}$ be the two within-leaf score ranges. Then
\begin{equation}
0\le \E C_2-C_2^* \le
\frac{1}{2n}\sum_g s_g R_{u,g}R_{v,g}.
\end{equation}
\end{proposition}
Thus randomization in dense scalar score regions costs little in squared distance even if many donors exchange labels. This is a statement about the matching criterion. Correct conditional sampling would additionally require that the keys retain the relevant information about the field.

\subsection{Partial records}
For fixed conditions, all supplied fields are visible from the start, including explicit nulls and fields late in the plan. Requests with identical masks share donor keys. For each free block we filter donors by hard rules as they become decidable, then sample uniformly from the nearest eligible keys in squared Euclidean distance, including ties at the neighborhood boundary. Donors may recur across requests. An empty eligible set raises an error. For imputation, the same procedure can exclude a known source row, prefers observed donor values and allows exact completions. This local sampler accommodates one request without requiring a full permutation.

\section{Experimental Design}
\label{sec:design}

\paragraph{Data and comparators.}
We evaluate all ten public tasks in the study, spanning 212 to 227,847 training records and six to thirty modeled fields. We use row-level training, validation and test splits of approximately 80/10/10, or 70/15/15 for the three smallest tables. Each method generates 5,000 rows per task, increased to 50,000 on Credit Card Fraud to measure rare events. The reference is the same held-out table for all four methods. We give each dataset equal weight.

We chose one strong, publicly implemented representative per neural generator family. CTGAN has a benchmark record on imbalanced mixed-type data \citep{ctgan}. TabularARGN supports heterogeneous autoregressive generation across multiple data regimes \citep{argn}. TabSyn reports strong marginal and pairwise fidelity on six benchmarks \citep{tabsyn}. The contrast with TabSyn is particularly direct. Both methods learn latent representations, but only one of these two samplers explicitly budgets every donor value. We compare the three implementations at equal output budgets, including their preprocessing and output procedures.

\paragraph{Quality score.}
We use the benchmark's existing composite $Q=(U+A+D+V)/4$. Marginal fidelity $U$ averages a column score with weight 0.8 on distributional similarity and 0.2 on missing-rate similarity. Distributional similarity is one minus the Kolmogorov--Smirnov distance for numeric fields and one minus total variation for discrete fields. Association fidelity $A$ is one minus mean absolute error over off-diagonal pairs of mixed-type association strengths. The linear detection term is $D=1-2|\overline{\mathrm{AUC}}-0.5|$, using twenty balanced draws with five-fold logistic detectors. Validity $V$ is the fraction of rows passing all checked domain and schema rules.

\begin{table*}[t]
\caption{Full-suite means. Rank is the average within-dataset rank by $Q$. The sensitivity score $Q_{-V}$ omits validity and reweights the other terms equally. $G$ averages the absolute boosted gap over five draws (Figure~\ref{fig:compare} and Table~\ref{tab:draws}). Bold marks the best value in each column.}
\label{tab:means}
\centering\small
\begin{tabular*}{\textwidth}{@{\extracolsep{\fill}}lrrrrrrrr@{}}
\toprule
Generator & $Q\uparrow$ & Rank $\downarrow$ & $U\uparrow$ & $A\uparrow$ & $D\uparrow$ & $V\uparrow$ & $Q_{-V}\uparrow$ & $G\downarrow$\\
\midrule
TabJEPA & \textbf{0.9666} & \textbf{1.30} & \textbf{0.9637} & 0.9464 & \textbf{0.9564} & \textbf{1.0000} & \textbf{0.9555} & \textbf{0.0744} \\
TabSyn & 0.9523 & 1.90 & 0.9548 & \textbf{0.9503} & 0.9101 & 0.9938 & 0.9384 & 0.1265 \\
TabularARGN & 0.9343 & 2.80 & 0.9566 & 0.8885 & 0.9360 & 0.9563 & 0.9270 & 0.1938 \\
CTGAN & 0.7288 & 4.00 & 0.8786 & 0.8664 & 0.5567 & 0.6134 & 0.7672 & 0.4247 \\
 
\bottomrule
\end{tabular*}
\end{table*}

\begin{table}[t]
\caption{Quality $Q$ by dataset. $\Delta$ is TabJEPA minus the strongest comparator on that row. ARGN denotes TabularARGN. Ranks use full precision.}
\label{tab:quality}
\centering\footnotesize\setlength{\tabcolsep}{4pt}
\begin{tabular*}{\columnwidth}{@{\extracolsep{\fill}}lrrrrr@{}}
\toprule
Dataset & TabJEPA & TabSyn & ARGN & CTGAN & $\Delta$\\
\midrule
Adult & \textbf{0.9892} & 0.9777 & 0.9730 & 0.6624 & +0.0114 \\
Bank & \textbf{0.9843} & 0.9694 & 0.9761 & 0.8328 & +0.0082 \\
Housing & \textbf{0.9842} & 0.9835 & 0.9620 & 0.8577 & +0.0007 \\
Fraud & \textbf{0.9929} & 0.8847 & 0.9773 & 0.7562 & +0.0155 \\
Fires & 0.9301 & \textbf{0.9373} & 0.8910 & 0.5233 & -0.0072 \\
Heart & \textbf{0.9319} & 0.9293 & 0.9188 & 0.8280 & +0.0026 \\
MAGIC & 0.9857 & \textbf{0.9862} & 0.9485 & 0.8738 & -0.0004 \\
Shoppers & \textbf{0.9766} & 0.9720 & 0.9499 & 0.6100 & +0.0045 \\
Penguins & \textbf{0.9239} & 0.9125 & 0.8067 & 0.5511 & +0.0114 \\
Weather & 0.9676 & \textbf{0.9701} & 0.9401 & 0.7926 & -0.0025 \\
 
\bottomrule
\end{tabular*}
\end{table}

\paragraph{Independent diagnostics.}
We separately train a histogram gradient-boosted detector on five balanced draws and compute
\begin{equation}
 G=\frac{1}{5}\sum_{s=17}^{21} |\mathrm{AUC}_s-0.5|.
\end{equation}
Taking absolute values before averaging prevents reversals around chance from cancelling. A lower $G$ means less distinguishability for this detector. For task transfer, we train a class-balanced logistic model or ridge regressor on synthetic rows and test on real rows. We also fit the same learner to real training data as a reference. Neither diagnostic enters $Q$.

\paragraph{Scope of replication.}
Each benchmark cell uses one saved synthetic table generated with seed 17. Repeated detector draws vary subsamples and folds, with the generated table fixed. The binary matching rule was developed with exploratory comparisons on Bank and Shoppers, so this is a development benchmark. Reported differences are descriptive. The proposal experiments below vary the donor set or order and sampling randomness with fixed trained weights. Appendix~\ref{app:fit} gives the full protocol.

\section{Results}
\subsection{Which parts of the distribution improve?}
TabJEPA leads on seven datasets and places second to TabSyn on the other three (Tables~\ref{tab:means} and~\ref{tab:quality}). Its mean $Q$ is 0.9666, compared with 0.9523 for TabSyn, 0.9343 for TabularARGN and 0.7288 for CTGAN. TabJEPA's lead over the strongest alternative ranges up to 0.0155 on Fraud. Its largest deficit is 0.0072 on Forest Fires. The ranking on MAGIC turns on just 0.0004.

\paragraph{Decomposing the lead.}
Marginal fidelity is highest for TabJEPA on nine tables. TabSyn has slightly stronger mean pairwise fidelity (0.9503 versus 0.9464). Of the four terms, linear detection contributes most to the difference against TabSyn, accounting for $(0.9564-0.9101)/4=0.0116$ of the 0.0144 mean lead. Fraud has a large influence on that comparison. Leaving out one dataset at a time, the mean advantage over TabSyn ranges from 0.0039 to 0.0168 and remains positive in all ten cases.

\paragraph{Does validity explain the ranking?}
TabJEPA enforces explicit rules at sampling time, while the baseline adapters perform schema alignment without these repairs. All 95,000 returned TabJEPA rows pass the checks. Removing $V$ from the score leaves the seven winning datasets unchanged. The mean of just $U$ and $A$ is 0.9551 for TabJEPA and 0.9526 for TabSyn. These comparisons remove the direct reward for validity. Repairs can still affect the other scores.

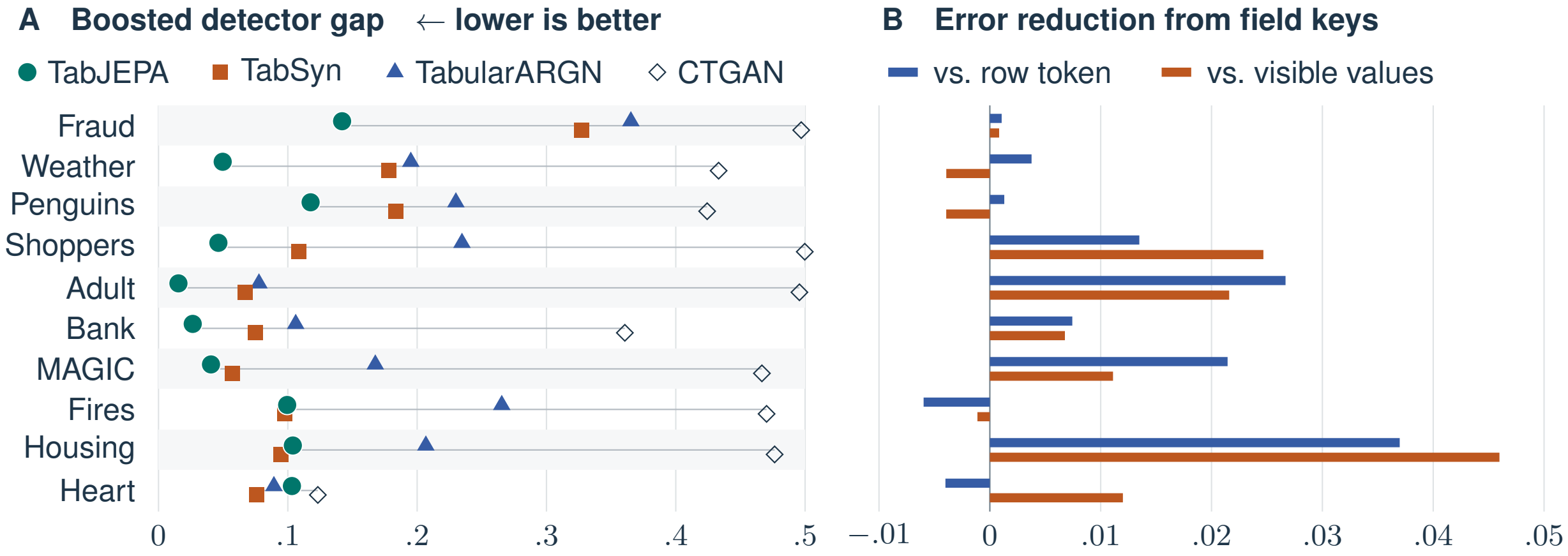
\begin{figure*}[t]
\centering
\begin{tikzpicture}[x=.957cm,y=.42cm,font=\footnotesize\sffamily,text=ink,
 ours/.style={circle,fill=teal,draw=white,line width=.35pt,minimum size=5.7pt,inner sep=0},
 syn/.style={rectangle,fill=amber,minimum size=4.4pt,inner sep=0},
 argn/.style={regular polygon,regular polygon sides=3,fill=bluekey,minimum size=6pt,inner sep=0},
 gan/.style={diamond,draw=ink,minimum size=5pt,inner sep=0}]
\node[anchor=west,font=\small\sffamily\bfseries] at (-1.65,11.55) {A\quad Boosted detector gap\quad $\leftarrow$ lower is better};
\node[anchor=west,font=\small\sffamily\bfseries] at (7.7,11.55) {B\quad Error reduction from field keys};
\foreach \x/\s/\lab in {-1.42/ours/TabJEPA,0.67/syn/TabSyn,2.56/argn/TabularARGN,5.4/gan/CTGAN}{
 \node[\s] at (\x,10.32) {};
 \node[anchor=west] at (\x+.09,10.32) {\lab};
}
\foreach \x/\col/\lab in {7.9/bluekey/vs.\ row token,10.86/amber/vs.\ visible values}{
 \draw[\col,line width=2.7pt] (\x,10.32)--++(.32,0);
 \node[anchor=west] at (\x+.36,10.32) {\lab};
}
\foreach \x/\v in {0/0,1.4/.1,2.8/.2,4.2/.3,5.6/.4,7/.5,7.8/-.01,9/0,10.2/.01,11.4/.02,12.6/.03,13.8/.04,15/.05}{
 \draw[ink!14] (\x,-.52)--(\x,9.5);
 \node at (\x,-1.1) {$\v$};
}
\draw[ink!60] (9,-.52)--(9,9.5);
\node[anchor=east] at (-.12,9) {Fraud};
\fill[ink!4] (0,8.51) rectangle (7,9.49);
\draw[ink!34] (1.9874016540000001,9) -- (6.958113064,9);
\node[gan] at (6.958113064,8.89) {};
\node[argn] at (5.113854676,9.11) {};
\node[syn] at (4.581245032,8.89) {};
\node[ours] at (1.9874016540000001,9.11) {};
\draw[bluekey,line width=2.7pt] (9,9.18) -- (9.127896248467987,9.18);
\draw[amber,line width=2.7pt] (9,8.82) -- (9.100581420390755,8.82);
\node[anchor=east] at (-.12,8) {Weather};
\draw[ink!34] (0.6948770876337024,8) -- (6.063689247513606,8);
\node[gan] at (6.063689247513606,7.89) {};
\node[argn] at (2.7313332707825113,8.11) {};
\node[syn] at (2.4959748545693374,7.89) {};
\node[ours] at (0.6948770876337024,8.11) {};
\draw[bluekey,line width=2.7pt] (9,8.18) -- (9.451592533502303,8.18);
\draw[amber,line width=2.7pt] (9,7.82) -- (8.528465187633524,7.82);
\node[anchor=east] at (-.12,7) {Penguins};
\fill[ink!4] (0,6.51) rectangle (7,7.49);
\draw[ink!34] (1.6465205690119187,7) -- (5.939638600538255,7);
\node[gan] at (5.939638600538255,6.89) {};
\node[argn] at (3.2193002691272574,7.11) {};
\node[syn] at (2.570165321030373,6.89) {};
\node[ours] at (1.6465205690119187,7.11) {};
\draw[bluekey,line width=2.7pt] (9,7.18) -- (9.156345781827564,7.18);
\draw[amber,line width=2.7pt] (9,6.82) -- (8.52781403998374,6.82);
\node[anchor=east] at (-.12,6) {Shoppers};
\draw[ink!34] (0.6482977907489956,6) -- (6.9964288368856185,6);
\node[gan] at (6.9964288368856185,5.89) {};
\node[argn] at (3.2853475885177095,6.11) {};
\node[syn] at (1.5201570227765901,5.89) {};
\node[ours] at (0.6482977907489956,6.11) {};
\draw[bluekey,line width=2.7pt] (9,6.18) -- (10.61825421631374,6.18);
\draw[amber,line width=2.7pt] (9,5.82) -- (11.961406689010811,5.82);
\node[anchor=east] at (-.12,5) {Adult};
\fill[ink!4] (0,4.51) rectangle (7,5.49);
\draw[ink!34] (0.21577014877844156,5) -- (6.938638438807357,5);
\node[gan] at (6.938638438807357,4.89) {};
\node[argn] at (1.0874536859564508,5.11) {};
\node[syn] at (0.9389538270680775,4.89) {};
\node[ours] at (0.21577014877844156,5.11) {};
\draw[bluekey,line width=2.7pt] (9,5.18) -- (12.201203094414236,5.18);
\draw[amber,line width=2.7pt] (9,4.82) -- (11.59119292470293,4.82);
\node[anchor=east] at (-.12,4) {Bank};
\draw[ink!34] (0.3704965892010635,4) -- (5.048658162151051,4);
\node[gan] at (5.048658162151051,3.89) {};
\node[argn] at (1.4852574478745133,4.11) {};
\node[syn] at (1.0499572847214194,3.89) {};
\node[ours] at (0.3704965892010635,4.11) {};
\draw[bluekey,line width=2.7pt] (9,4.18) -- (9.892768765104032,4.18);
\draw[amber,line width=2.7pt] (9,3.82) -- (9.812630649226595,3.82);
\node[anchor=east] at (-.12,3) {MAGIC};
\fill[ink!4] (0,2.51) rectangle (7,3.49);
\draw[ink!34] (0.5681394646843599,3) -- (6.532428535572164,3);
\node[gan] at (6.532428535572164,2.89) {};
\node[argn] at (2.346919231624025,3.11) {};
\node[syn] at (0.7971345675203808,2.89) {};
\node[ours] at (0.5681394646843599,3.11) {};
\draw[bluekey,line width=2.7pt] (9,3.18) -- (11.573863594297752,3.18);
\draw[amber,line width=2.7pt] (9,2.82) -- (10.333551657325657,2.82);
\node[anchor=east] at (-.12,2) {Fires};
\draw[ink!34] (1.365525383707202,2) -- (6.582998819362456,2);
\node[gan] at (6.582998819362456,1.89) {};
\node[argn] at (3.7159386068476974,2.11) {};
\node[syn] at (1.365525383707202,1.89) {};
\node[ours] at (1.3929161747343568,2.11) {};
\draw[bluekey,line width=2.7pt] (9,2.18) -- (8.282904446233045,2.18);
\draw[amber,line width=2.7pt] (9,1.82) -- (8.86556186767359,1.82);
\node[anchor=east] at (-.12,1) {Housing};
\fill[ink!4] (0,0.51) rectangle (7,1.49);
\draw[ink!34] (1.3225778010636375,1) -- (6.670054383750977,1);
\node[gan] at (6.670054383750977,0.89) {};
\node[argn] at (2.8942145904693226,1.11) {};
\node[syn] at (1.3225778010636375,0.89) {};
\node[ours] at (1.4542162430142418,1.11) {};
\draw[bluekey,line width=2.7pt] (9,1.18) -- (13.437295765850992,1.18);
\draw[amber,line width=2.7pt] (9,0.8200000000000001) -- (14.516998806444152,0.8200000000000001);
\node[anchor=east] at (-.12,0) {Heart};
\draw[ink!34] (1.0626172839506174,0) -- (1.7249382716049382,0);
\node[gan] at (1.7249382716049382,-0.11) {};
\node[argn] at (1.2492839506172841,0.11) {};
\node[syn] at (1.0626172839506174,-0.11) {};
\node[ours] at (1.444246913580247,0.11) {};
\draw[bluekey,line width=2.7pt] (9,0.18) -- (8.519181248641864,0.18);
\draw[amber,line width=2.7pt] (9,-0.18) -- (10.440431631646492,-0.18);
\end{tikzpicture}
\caption{Two tests of synthesis quality. \textbf{A.} Mean absolute distance from chance AUC over five draws of the nonlinear detector. Each line spans the four generators. \textbf{B.} Association error of an alternative key minus that of the field prediction, averaged over three proposal batches. Positive bars favor field keys. Datasets are ordered by the gap reduction against TabSyn in A. The two panels use different reference populations and scales.}
\label{fig:compare}
\end{figure*}

\subsection{Can a nonlinear detector separate the tables?}
The archived boosted detector places TabJEPA closest to chance on all ten tables. Repeating the test changes three of those rankings. Across five draws, TabJEPA has the lowest mean gap on seven tables and wins 42 of the 50 dataset--draw comparisons. The mean gap is 0.0744 for TabJEPA, 0.1265 for TabSyn, 0.1938 for TabularARGN and 0.4247 for CTGAN. This is a 41.1\% reduction relative to TabSyn, computed before rounding. The largest differences occur on Fraud and Weather (Figure~\ref{fig:compare}A). On Weather the advantage in $G$ coexists with a small deficit in $Q$. A nonlinear detector and a weighted average of low-order statistics can disagree even on the same sample.

\subsection{Does the choice of key matter?}
\label{sec:ablation}
To separate key quality from the frequency guarantee, we rerun the full assignment procedure on three donor batches per dataset. For each seed we sample up to 512 training donors without replacement. We compare four keys on exactly these donors. \emph{Flat} assigns a constant key, producing a random permutation within each applicable stratum. \emph{Visible} concatenates encoded numeric values, one-hot categories and state indicators. \emph{Row} uses the trained encoder's context token. \emph{Field} uses Equation~\ref{eq:key} with the same encoder.

We keep the block order, minimum group size and smoothing fixed, disable the binary projection throughout and measure association error against the corresponding donors before final repair, rejection or truncation. The reference is deliberately the empirical distribution being rearranged. This probes how much structure survives assignment and does not estimate out-of-sample quality. We verified bijectivity for every block in all 120 batches.

Mean error drops from 0.1625 for flat keys to 0.0556 for visible values and 0.0545 for the row token. Field predictions reduce it further to 0.0442. They outperform the row token on eight datasets and visible values on seven (Figure~\ref{fig:compare}B). Housing shows the largest gain against visible values, from 0.0966 to 0.0506. Weather and Penguins favor visible values. The same encoder supports both learned alternatives, so the comparison tests the readout used for assignment. It does not isolate the contribution of the latent loss during training.

\subsection{Would a linear prediction suffice?}
\label{sec:linear}
A more demanding control estimates each field directly from the visible inputs. We fit a ridge regression per block, predicting the encoded value or category indicators and the cell state. We use its fitted outputs as matching keys in the same sampler. This tests a simple form of predictive matching with access to the outcomes in the current donor pool.

The linear key is competitive on the small proposal batches. Its mean association error is 0.0432, compared with 0.0442 for the frozen field predictor. We therefore also compare the two at the full sample budgets, including the binary projection and screening. Their mean quality scores are close, with a small advantage for linear matching (0.9693 versus 0.9666). TabJEPA reduces the mean boosted gap by 57.2\%, from 0.1740 to 0.0744, and leads on seven tables (Appendix~\ref{app:controls}). On Fraud, for example, the archived detector AUC is 0.633 for TabJEPA and the same detector reaches 0.993 for linear matching. The two generators have nearly identical marginal fidelity on this task. A method that reconstructs linear trends can leave combinations of values that a tree ensemble readily separates.

\paragraph{What can we attribute to the training loss?}
We also trained 18 compact models on the three smallest tables, toggling the cosine term in Equation~\ref{eq:loss} across three paired initialization seeds. Average proposal errors were 0.0605 with and 0.0600 without the term. These runs support a distinction between the empirical value of querying a particular field and the unresolved contribution of the cosine term to full-scale synthesis.

\subsection{Frequency and placement of a rare class}
\begin{table}[t]
\caption{Fraud transfer. Positive counts are out of 50,000 synthetic rows. Recall, precision and balanced accuracy (BA) are measured on the same 28,480 real transactions, of which 55 are positive.}
\label{tab:fraud}
\centering\small
\begin{tabular*}{\columnwidth}{@{\extracolsep{\fill}}lrrrr@{}}
\toprule
Training data & Positives & Recall & Precision & BA\\
\midrule
TabJEPA & 98 & .873 & .049 & .920\\
TabSyn & 45 & .727 & .870 & .864\\
TabularARGN & 24 & .509 & .757 & .754\\
CTGAN & 16,221 & .855 & .046 & .910\\
\bottomrule
\end{tabular*}
\end{table}

The fraud rate is 0.193\% in the holdout and 0.196\% in the TabJEPA sample. A learner trained on this sample detects 48 of the 55 positives, the same count as the real-trained learner. TabSyn yields fewer positive examples and a more precise classifier at the default decision threshold (Table~\ref{tab:fraud}). This distinction matters for applications with a fixed investigation budget. Matching prevalence and achieving high balanced accuracy leave the false-alarm burden undetermined.

Across all six binary tasks, mean balanced accuracy is 0.8241 for TabJEPA and 0.8264 for TabSyn. TabJEPA leads on Bank, Fraud and MAGIC. The largest shortfall is on Shoppers, where TabJEPA scores 0.7346 versus 0.8059 for TabSyn despite higher $Q$. On the four regressions, TabJEPA gives the lowest synthetic-training RMSE on Penguins and TabSyn leads on the other three (Appendix~\ref{app:utility}).

\subsection{Changing the query without retraining}
We used the Weather checkpoint for two additional requests. First, we supplied only city and precipitation from each of the 292 held-out days. Precipitation normally comes last. All 292 generated records retained both inputs and respected the minimum--maximum ordering. This tests feasibility for non-prefix conditions.

Next, we hid the daily high in each test row and kept all other fields visible. All 5,840 completions respected the ordering constraint. Averaging 20 draws per day yielded an RMSE of $3.21\,^\circ\mathrm C$, compared with $8.90\,^\circ\mathrm C$ for the training mean of each city. This is a same-day imputation exercise with observed covariates. The row split does not test forecasting.

\section{When Does a Learned Key Help?}
The proposal guarantee gives a useful starting point for interpreting the results. Fix any binary donor field with $r$ positive records. Each full transfer places exactly $r$ positives, independent of the quality of the representation. Under a flat key, any specified group of $s$ requests would receive a hypergeometric count with expectation $sr/n$ in the absence of constraints. With predictive grouping, the expected count becomes
\[
  \sum_g s_g^{\,\mathrm{req}}\frac{r_g}{n_g},
\]
where $s_g^{\,\mathrm{req}}$ is the number of group members in leaf $g$ and $r_g$ of its $n_g$ donors are positive. This follows by applying Proposition 1 to indicator functions. A useful representation changes the local rates available to a group without changing the global total.

The distinction is visible on MAGIC. The linear and neural assignments differ by only 0.0040 in $Q$, yet their five-draw boosted gaps are 0.3702 and 0.0406. In contrast, on Penguins the linear control has a smaller gap. With only 242 donors and 51 test rows, a low-dimensional predictor is a serious comparator. The benchmark therefore suggests testing both distributional fidelity and nonlinear distinguishability when deciding whether to learn the key.

\paragraph{Access to the underlying table.} A fitted sampler can report exactly how often each donor contributed to a particular field. For all six datasets whose requested samples fit inside a single batch, every assigned block used distinct donors across retained rows. The price is retaining a private donor store at inference. This design fits controlled synthesis inside a data holder's environment, where the training records remain available and the output undergoes a separate release review.

\section{Conclusion}
A predictive embedding can guide synthesis by determining which observed values should move together. Balanced assignment fixes the supply of each block and makes the choice of representation testable independently of its marginal counts. On ten datasets, field-specific matching improves dependence recovery over a generic row token and the complete system leads the three external baselines on average quality. The linear control shows why marginal and pairwise scores alone are insufficient to assess a matching rule. The next test is whether the reduction in nonlinear distinguishability persists across independent training splits and full-size retraining runs.

\section*{Impact Statement}
TabJEPA could support software testing and exploratory analysis when direct access to a source table is restricted. It requires private access to training records during synthesis. Preserving rare values can expose sensitive information, including through combinations of attributes. Exact-copy screening provides no formal privacy guarantee \citep{privacy}. Access controls and a disclosure assessment remain necessary before sharing outputs. Differences in subgroup coverage and downstream error also warrant evaluation before using a generated table for decisions about people.

\section*{AI Disclosure Statement}
OpenAI Codex assisted with the literature search, analysis of existing results, design and implementation of additional experiments, mathematical derivations, figure preparation and drafting of the manuscript. The benchmark generators and scoring procedures operate without a language model.
\ifdefined\preprintmode
\section*{Code Availability}
\noindent\href{https://github.com/samfallahian/tab-jepa}{github.com/samfallahian/tab-jepa}
\fi
\clearpage
\bibliography{references}
\bibliographystyle{icml2027}
\clearpage
\appendix
\onecolumn
\section{Assignment Analysis and Implementation}
\label{app:proof}
\subsection{Proof of Proposition 1}
Each recursive split produces two pairs of subsets with identical cardinalities on their respective sides. A terminal permutation is a bijection, and taking the disjoint union of child bijections gives a parent bijection. This also applies to prior stratification into equal-size pools. Consequently, for any block statistic $f$, including an indicator of a joint value and missingness pattern,
\[
  \frac1n\sum_i f(x_{\pi(i),B})=\frac1n\sum_i f(x_{i,B}).
\]
This equality holds immediately after transfer, even when already-visible fields have been smoothed. A subsequent swap of two assigned indices preserves it. Perturbation, value repair, rejection and truncation need not preserve it.

Condition on all keys and leaf memberships. In a leaf of size $s$ each request receives a uniform draw from the same finite list of donor values. Thus $\E b_{\pi(i)}=\bar b_g$ and $\Var b_{\pi(i)}=S^2_{b,g}$. The sum of the permuted values is fixed, so exchangeability gives $\Cov(b_{\pi(i)},b_{\pi(j)})=-S^2_{b,g}/(s-1)$ for different indices when $s>1$. Write $\tilde a_i=a_i-\bar a_g$. Centering the weights changes only the constant part of the sum. The leaf variance is
\[
 \Var\left(\sum_{i\in g}a_i b_{\pi(i)}\right)
 = S^2_{b,g}\left(\sum_{i\in g}\tilde a_i^2-\frac{\sum_{i\ne j\in g}\tilde a_i\tilde a_j}{s-1}\right)
 = \frac{s^2}{s-1}S^2_{a,g}S^2_{b,g}.
\]
A singleton contributes zero variance. Independence across leaves and the $1/n$ factor in $C$ give Equation~\ref{eq:variance}. Summing the leaf expectations proves the mean identity. Both statements condition on the partition at the current step, so they do not require independence between successive blocks. \hfill$\square$

\subsection{Proof of Proposition 2}
For $u_i\le u_j$ and $v_k\le v_l$, crossing the two assignments increases their combined squared cost by $2(u_j-u_i)(v_l-v_k)\ge0$. Repeated uncrossing proves that matching sorted scores minimizes cost. In one dimension every nondegenerate projection preserves or reverses both orders together. A common rank cut therefore leaves corresponding intervals of the two sorted lists in each leaf, up to permutations of ties. The global sorted optimum can be implemented leaf by leaf.

Write $u_g^\uparrow,v_g^\uparrow$ for the sorted lists in a leaf. In the difference of expected and sorted costs, the squared-norm terms cancel. Uniform permutation replaces the within-leaf mean product by the product of the means. Hence
\[
 \E C_2-C_2^*=\frac{2}{n}\sum_g s_g\,\Cov_g(u_g^\uparrow,v_g^\uparrow)
 \ \le\ \frac{2}{n}\sum_g s_g S_{u,g}S_{v,g}
 \ \le\ \frac{1}{2n}\sum_g s_g R_{u,g}R_{v,g}.
\]
Here covariances use denominator $s_g$. The last step follows by bounding variance by the mean squared distance to the range midpoint. The argument applies to scalar scores before any swaps. For vector keys different nodes can choose different directions, so the sorted-order argument no longer applies. \hfill$\square$

\subsection{Cost and access requirements}
For $d$-dimensional keys a node with $s$ rows per side costs $O(sd+s\log s)$ for centering, three power iterations, projection and sorting. The central cut restriction gives logarithmic depth, hence $O(nd\log n+n\log^2 n)$ work per block in addition to network inference. A depth-first implementation uses $O(nd+n)$ working storage for the partitioner, without a dense $n$-by-$n$ matrix. A donor key array occupies $4nd$ bytes in single precision. At $n=227{,}847$ and $d=192$ this is about 167 MiB. The sampler caches up to 256 MiB of arrays per fitted instance, keyed by visible set and query field. Generating even a short unconditional sample requires a complete proposal batch. Conditional queries scan donor keys in chunks.

\clearpage
\section{Data and Training Protocol}
\label{app:fit}
\begin{table}[h]
\caption{Archived runs. $p$ counts modeled columns, $b$ is the training batch size, $k$ controls the sparse relationship matrix and $m$ is the minimum group size. Epoch is the validation-selected epoch. Proposals include unused rows of the last batch. Hard and Copy count rejections for unresolved hard violations and exact training matches, respectively.}
\label{tab:protocol}
\centering\small
\begin{tabular*}{\textwidth}{@{\extracolsep{\fill}}lrrrrrrrrrrr@{}}
\toprule
Dataset & $p$ & Train & Test & Output & $b$ & $k$ & $m$ & Epoch & Proposals & Hard & Copy\\
\midrule
Adult & 15 & 26,049 & 3,256 & 5,000 & 256 & 6 & 12 & 91 & 26,049 & 0 & 1 \\
Bank & 17 & 8,930 & 1,116 & 5,000 & 256 & 6 & 12 & 58 & 8,930 & 0 & 0 \\
Housing & 10 & 16,512 & 2,064 & 5,000 & 256 & 4 & 12 & 70 & 16,512 & 77 & 0 \\
Fraud & 30 & 227,847 & 28,480 & 50,000 & 512 & 6 & 12 & 85 & 227,847 & 0 & 0 \\
Fires & 13 & 363 & 77 & 5,000 & 32 & 4 & 5 & 140 & 5,082 & 0 & 0 \\
Heart & 14 & 212 & 45 & 5,000 & 32 & 4 & 5 & 116 & 5,088 & 0 & 2 \\
MAGIC & 11 & 15,216 & 1,902 & 5,000 & 256 & 4 & 12 & 113 & 15,216 & 76 & 0 \\
Shoppers & 18 & 9,864 & 1,233 & 5,000 & 256 & 6 & 8 & 61 & 9,864 & 0 & 135 \\
Penguins & 11 & 242 & 51 & 5,000 & 32 & 4 & 5 & 116 & 5,082 & 0 & 0 \\
Weather & 6 & 2,338 & 292 & 5,000 & 256 & 6 & 12 & 91 & 7,014 & 28 & 0 \\
 
\bottomrule
\end{tabular*}
\end{table}

\paragraph{Sources and targets.}
We use the following table variants. The names in parentheses identify outcome fields. For files with multiple public variants, Table~\ref{tab:protocol} specifies the dimensions of the actual split.
\begin{itemize}
\item \href{https://archive.ics.uci.edu/dataset/2/adult}{Adult} (income, Becker and Kohavi), \href{https://archive.ics.uci.edu/dataset/222/bank+marketing}{Bank Marketing} (deposit, Moro et al., 11,162-row variant), \href{https://archive.ics.uci.edu/dataset/45/heart+disease}{Cleveland Heart Disease} (binary disease indicator, Janosi et al., 302 distinct records), \href{https://archive.ics.uci.edu/dataset/159/magic+gamma+telescope}{MAGIC Gamma Telescope} (class, Bock), and \href{https://archive.ics.uci.edu/dataset/468/online+shoppers+purchasing+intention+dataset}{Online Shoppers} (revenue, Sakar and Kastro) are classification tasks from the UCI Machine Learning Repository.
\item \href{https://www.kaggle.com/datasets/mlg-ulb/creditcardfraud}{Credit Card Fraud} (class, ULB and Worldline) uses the 28 anonymized components and amount. Elapsed time is excluded from the modeled fields.
\item California Housing (median house value, Pace and Barry, 1997) includes ocean proximity. \href{https://doi.org/10.24432/C5D88D}{Forest Fires} (burned area in hectares, Cortez and Morais, UCI) includes month and weekday.
\item \href{https://allisonhorst.github.io/palmerpenguins/reference/penguins_raw.html}{Palmer Penguins} (body mass in grams, Palmer Station LTER) retains egg date, clutch completion and isotope measurements. \href{https://vega.github.io/vega-datasets/datasets/weather/}{Vega Weather} (precipitation, NOAA via Vega) retains city and date and omits the derived weather label.
\end{itemize}

\paragraph{Splits and representation.}
A NumPy permutation with seed 17 allocates the test split first and the validation split second, rounding both counts down. The remainder trains the generator. We fit transformations and vocabularies to training rows. For the attention bias we estimate absolute correlation for numeric pairs, normalized mutual information for discrete pairs and the correlation ratio for mixed pairs on co-observed encoded values. Fields sharing a schema group receive a floor of 0.25. We retain the largest $k$ off-diagonal neighbors per row and symmetrize by taking the maximum. An extra row token attends to the visible context.

\paragraph{Optimization.}
All main fits use seed 42, six encoder layers, three predictor layers, six heads, width 192, feed-forward width 768, dropout 0.1 and 32 radial basis centers. A shared decoder uses discrete cross-entropy, discretized five-component logistic mixtures for numeric fields, and a missing-state loss where applicable. Shoppers uses bins based on output precision and an explicit mixture for zero mass. Other runs use quantile bins. Mask probabilities are 0.30 for prefixes, 0.05 for all hidden, 0.15 for a single field, 0.10 for groups and 0.05 for rare discrete targets. Remaining random masks use a rate drawn uniformly from $[0.1,1]$ and hide at least one field.

We use AdamW with peak learning rate $3\times10^{-4}$, decay 0.01 for eligible weights, gradient norm clipping at 1 and a 160-epoch cap. Warmup spans approximately 4.5 epochs. Eight stale epochs or arrival at the final 30 epochs triggers a 30-epoch cosine anneal to 5\% of peak. Teacher momentum follows a cosine schedule from 0.99 toward 0.999. The validation score combines the all-hidden reconstruction and missingness terms with masked teacher numeric and categorical reconstruction. The constraint penalty weight is zero.

\clearpage
\section{Sampling and Evaluation Details}
\label{app:utility}
\paragraph{Block plans.}
The following lists specify the generation order. A plus sign joins fields transferred together. All other fields occupy singleton blocks. Repeated field families are expanded in their original numerical order.
\begin{itemize}
\item \textbf{Adult.} Age, work class, final weight, education + education number, marital status, occupation, relationship, race, sex, capital gain, capital loss, weekly hours, native country, income.
\item \textbf{Bank.} Age, job, marital status, education, default, balance, housing, loan, previous, days since contact, previous outcome, contact, month, day, campaign, duration, deposit.
\item \textbf{Housing.} Longitude, latitude, ocean proximity, median age, rooms, bedrooms, population, households, median income, median value. \textbf{Fraud.} V1 through V28, amount, class.
\item \textbf{Fires.} X, Y, month, day, temperature, humidity, wind, rain, FFMC, DMC, DC, ISI, area. \textbf{Heart.} Age, sex, cp, trestbps, chol, fbs, restecg, thalach, exang, oldpeak, slope, thal, ca, target.
\item \textbf{MAGIC.} Length, width, size, concentration, single-pixel concentration, asymmetry, third moments along both axes, alpha, distance, class.
\item \textbf{Shoppers.} Month, weekend, special day, visitor type, region, traffic type, browser, operating system, then count followed by duration for administrative, informational and product pages, bounce rates, exit rates, page values, revenue.
\item \textbf{Penguins.} Species, island, egg date, clutch completion, sex, bill length and depth, flipper length, nitrogen and carbon isotopes, body mass. \textbf{Weather.} City, date, low, high, wind, precipitation.
\end{itemize}

\paragraph{Comparators.}
CTGAN uses two 256-unit layers in each network, latent dimension 128 and packing factor 10. The standard schedule is 300 epochs at batch size 500. Fires and Penguins use batches of 100. Heart uses 2,000 epochs at 100 and Fraud uses 100 epochs at 1,000. TabularARGN uses the local MOSTLY AI Medium model, up to 100 epochs, flexible generation enabled and value protection disabled. TabSyn uses the upstream preprocessing, VAE, diffusion training and sampling pipeline with its internal split drawn from the training pool. The adapters for CTGAN and TabSyn handle nullable numerics using indicators and represent dates in days. We compare equal sample counts without equalizing computation.

\begin{table}[h]
\caption{Train on synthetic, test on real. Real uses the labeled training split. BA denotes balanced accuracy (higher is better). RMSE is in each target's native units (lower is better). Bold identifies the best synthetic source. The Heart test set has only 45 rows.}
\label{tab:utility}
\centering\small
\begin{tabular*}{.93\textwidth}{@{\extracolsep{\fill}}llrrrrr@{}}
\toprule
Dataset & Metric & Real & TabJEPA & TabSyn & TabularARGN & CTGAN\\
\midrule
Adult & BA & 0.8173 & 0.8076 & \textbf{0.8182} & 0.8163 & 0.7949 \\
Bank & BA & 0.8447 & \textbf{0.8410} & 0.8296 & 0.8303 & 0.7035 \\
Housing & RMSE & 67680 & 71156 & \textbf{69327} & 73523 & 82224 \\
Fraud & BA & 0.9239 & \textbf{0.9201} & 0.8635 & 0.7544 & 0.9100 \\
Fires & RMSE & 125.11 & 126.10 & \textbf{124.18} & 126.18 & 127.36 \\
Heart & BA & 0.9328 & 0.8676 & 0.8676 & \textbf{0.9101} & 0.8686 \\
MAGIC & BA & 0.7772 & \textbf{0.7737} & 0.7732 & 0.7668 & 0.7549 \\
Shoppers & BA & 0.7907 & 0.7346 & \textbf{0.8059} & 0.7767 & 0.7489 \\
Penguins & RMSE & 350.98 & \textbf{354.22} & 354.51 & 746.90 & 1090.23 \\
Weather & RMSE & 6.654 & 6.837 & \textbf{6.637} & 6.963 & 7.167 \\
 
\bottomrule
\end{tabular*}
\end{table}
\paragraph{Prediction and two-sample tests.}
Numeric inputs receive median imputation, missing indicators and standardization. Categorical inputs receive a missing token and one-hot encoding with unknown levels ignored. We fit preprocessing inside each training fold. Transfer excludes rows without observed targets, uses ridge penalty 1 for regression and class-balanced logistic regression for classification. For detection, each class contributes the smaller of the two table sizes, capped at 10,000. We pool out-of-fold predictions from five shuffled stratified folds. The histogram gradient booster uses up to 200 iterations, learning rate 0.1 and up to 31 leaves. The logistic detector uses seeds 17--36 and the boosted detector uses 17--21.

\clearpage
\section{Disaggregated Benchmark Results}
\label{app:detail}
\begin{table}[h]
\caption{All 40 evaluations. $U,A,D,V$ enter $Q$ with equal weights. AUC is the raw boosted AUC at seed 17, with chance at 0.5. Target error is the mean absolute difference in association strength between the outcome and each predictor. Full and Inputs count generated rows exactly matching a training row on all modeled fields or on predictors alone.}
\centering\small
\begin{tabular*}{\textwidth}{@{\extracolsep{\fill}}llrrrrrrrr@{}}
\toprule
Dataset & Generator & $U$ & $A$ & $D$ & $V$ & AUC & Target error & Full & Inputs\\
\midrule
Adult & TabJEPA & 0.9884 & 0.9828 & 0.9855 & 1.0000 & 0.5178 & 0.0184 & 0 & 0 \\
 & TabSyn & 0.9827 & 0.9770 & 0.9631 & 0.9882 & 0.5589 & 0.0177 & 0 & 0 \\
 & TabularARGN & 0.9817 & 0.9736 & 0.9369 & 0.9996 & 0.5754 & 0.0242 & 0 & 0 \\
 & CTGAN & 0.8843 & 0.9636 & 0.6491 & 0.1526 & 0.9953 & 0.0321 & 0 & 0 \\
Bank & TabJEPA & 0.9824 & 0.9654 & 0.9894 & 1.0000 & 0.5252 & 0.0338 & 0 & 0 \\
 & TabSyn & 0.9737 & 0.9601 & 0.9690 & 0.9746 & 0.5767 & 0.0338 & 0 & 0 \\
 & TabularARGN & 0.9762 & 0.9591 & 0.9706 & 0.9984 & 0.5975 & 0.0384 & 0 & 0 \\
 & CTGAN & 0.9246 & 0.9339 & 0.5404 & 0.9322 & 0.8615 & 0.0882 & 0 & 0 \\
Housing & TabJEPA & 0.9839 & 0.9677 & 0.9853 & 1.0000 & 0.5922 & 0.0203 & 0 & 0 \\
 & TabSyn & 0.9805 & 0.9769 & 0.9765 & 1.0000 & 0.6049 & 0.0193 & 0 & 0 \\
 & TabularARGN & 0.9792 & 0.9381 & 0.9361 & 0.9946 & 0.7095 & 0.0629 & 0 & 0 \\
 & CTGAN & 0.9408 & 0.9014 & 0.6585 & 0.9300 & 0.9785 & 0.0774 & 0 & 0 \\
Fraud & TabJEPA & 0.9946 & 0.9813 & 0.9955 & 1.0000 & 0.6330 & 0.0237 & 0 & 0 \\
 & TabSyn & 0.9694 & 0.9746 & 0.5948 & 1.0000 & 0.8286 & 0.0357 & 0 & 0 \\
 & TabularARGN & 0.9773 & 0.9759 & 0.9561 & 1.0000 & 0.8637 & 0.0379 & 0 & 0 \\
 & CTGAN & 0.8785 & 0.7954 & 0.3977 & 0.9532 & 0.9971 & 0.2815 & 0 & 0 \\
Fires & TabJEPA & 0.9238 & 0.8778 & 0.9189 & 1.0000 & 0.5829 & 0.0716 & 0 & 0 \\
 & TabSyn & 0.9114 & 0.8962 & 0.9416 & 1.0000 & 0.6217 & 0.0439 & 0 & 0 \\
 & TabularARGN & 0.9196 & 0.7544 & 0.8900 & 1.0000 & 0.8119 & 0.0816 & 0 & 0 \\
 & CTGAN & 0.7626 & 0.7777 & 0.1683 & 0.3846 & 0.9809 & 0.0579 & 0 & 0 \\
Heart & TabJEPA & 0.9214 & 0.8852 & 0.9210 & 1.0000 & 0.4681 & 0.1386 & 0 & 0 \\
 & TabSyn & 0.9086 & 0.9026 & 0.9060 & 1.0000 & 0.5570 & 0.0927 & 0 & 0 \\
 & TabularARGN & 0.9162 & 0.7892 & 0.9699 & 1.0000 & 0.6128 & 0.3272 & 0 & 0 \\
 & CTGAN & 0.8944 & 0.8959 & 0.7028 & 0.8190 & 0.6904 & 0.1110 & 0 & 0 \\
MAGIC & TabJEPA & 0.9868 & 0.9728 & 0.9833 & 1.0000 & 0.5453 & 0.0149 & 0 & 0 \\
 & TabSyn & 0.9819 & 0.9690 & 0.9993 & 0.9944 & 0.5609 & 0.0192 & 0 & 0 \\
 & TabularARGN & 0.9755 & 0.9486 & 0.9150 & 0.9548 & 0.6694 & 0.0337 & 0 & 0 \\
 & CTGAN & 0.9329 & 0.9001 & 0.7716 & 0.8906 & 0.9652 & 0.0584 & 0 & 0 \\
Shoppers & TabJEPA & 0.9843 & 0.9509 & 0.9711 & 1.0000 & 0.5560 & 0.0553 & 0 & 0 \\
 & TabSyn & 0.9787 & 0.9575 & 0.9646 & 0.9872 & 0.6343 & 0.0371 & 61 & 62 \\
 & TabularARGN & 0.9712 & 0.9424 & 0.8894 & 0.9968 & 0.7464 & 0.0495 & 48 & 48 \\
 & CTGAN & 0.8730 & 0.9254 & 0.6063 & 0.0354 & 0.9996 & 0.0588 & 0 & 0 \\
Penguins & TabJEPA & 0.9068 & 0.9095 & 0.8794 & 1.0000 & 0.6724 & 0.0768 & 0 & 0 \\
 & TabSyn & 0.9030 & 0.9135 & 0.8361 & 0.9976 & 0.7228 & 0.0895 & 0 & 0 \\
 & TabularARGN & 0.9090 & 0.6832 & 0.9182 & 0.7164 & 0.6874 & 0.4295 & 0 & 0 \\
 & CTGAN & 0.7986 & 0.6983 & 0.2086 & 0.4988 & 0.9619 & 0.4028 & 0 & 0 \\
Weather & TabJEPA & 0.9647 & 0.9711 & 0.9347 & 1.0000 & 0.5446 & 0.0535 & 0 & 2 \\
 & TabSyn & 0.9585 & 0.9757 & 0.9500 & 0.9964 & 0.6970 & 0.0299 & 0 & 0 \\
 & TabularARGN & 0.9594 & 0.9204 & 0.9779 & 0.9028 & 0.6972 & 0.0449 & 0 & 0 \\
 & CTGAN & 0.8968 & 0.8716 & 0.8643 & 0.5376 & 0.9295 & 0.1075 & 0 & 0 \\
 
\bottomrule
\end{tabular*}
\end{table}

\paragraph{Associations.}
We sample up to 20,000 rows per table using seed 17 and measure absolute Pearson correlation, bias-corrected Cram\'er's $V$ or the correlation ratio for numeric, discrete or mixed pairs. Numeric dates use days since the Unix epoch. For $p$ columns and association matrices $R,\hat R$, the score is $A=1-2\sum_{i<j}|R_{ij}-\hat R_{ij}|/[p(p-1)]$. It measures strengths and can miss a reversal of sign.

\paragraph{Screening.}
Across 326,684 proposals, the generator rejected 181 hard-rule violations and 138 exact copies. It also recorded six occupation repairs in Adult and 41 duration repairs in Shoppers. Proposal counts include rows beyond the output budget. The two Weather predictor matches illustrate why a full-row comparison alone cannot assess disclosure risk.

\clearpage
\section{Repeated Evaluations and Controls}
\begin{table}[h]
\caption{Absolute boosted AUC gap from chance, mean $\pm$ sample standard deviation across five evaluation seeds. A smaller gap indicates less distinguishability. The final row is the unweighted mean of the ten dataset means.}
\label{tab:draws}
\centering\small
\begin{tabular*}{\textwidth}{@{\extracolsep{\fill}}lrrrr@{}}
\toprule
Dataset & TabJEPA & TabSyn & TabularARGN & CTGAN\\
\midrule
Adult & \textbf{0.0154} $\pm$ 0.0048 & 0.0671 $\pm$ 0.0068 & 0.0777 $\pm$ 0.0039 & 0.4956 $\pm$ 0.0005 \\
Bank & \textbf{0.0265} $\pm$ 0.0161 & 0.0750 $\pm$ 0.0110 & 0.1061 $\pm$ 0.0107 & 0.3606 $\pm$ 0.0083 \\
Housing & 0.1039 $\pm$ 0.0093 & \textbf{0.0945} $\pm$ 0.0076 & 0.2067 $\pm$ 0.0044 & 0.4764 $\pm$ 0.0020 \\
Fraud & \textbf{0.1420} $\pm$ 0.0072 & 0.3272 $\pm$ 0.0037 & 0.3653 $\pm$ 0.0044 & 0.4970 $\pm$ 0.0003 \\
Fires & 0.0995 $\pm$ 0.0578 & \textbf{0.0975} $\pm$ 0.0289 & 0.2654 $\pm$ 0.0345 & 0.4702 $\pm$ 0.0115 \\
Heart & 0.1032 $\pm$ 0.0529 & \textbf{0.0759} $\pm$ 0.0297 & 0.0892 $\pm$ 0.0650 & 0.1232 $\pm$ 0.0699 \\
MAGIC & \textbf{0.0406} $\pm$ 0.0092 & 0.0569 $\pm$ 0.0131 & 0.1676 $\pm$ 0.0102 & 0.4666 $\pm$ 0.0015 \\
Shoppers & \textbf{0.0463} $\pm$ 0.0149 & 0.1086 $\pm$ 0.0201 & 0.2347 $\pm$ 0.0141 & 0.4997 $\pm$ 0.0001 \\
Penguins & \textbf{0.1176} $\pm$ 0.0447 & 0.1836 $\pm$ 0.0580 & 0.2300 $\pm$ 0.0505 & 0.4243 $\pm$ 0.0267 \\
Weather & \textbf{0.0496} $\pm$ 0.0147 & 0.1783 $\pm$ 0.0234 & 0.1951 $\pm$ 0.0140 & 0.4331 $\pm$ 0.0043 \\
\midrule Mean & \textbf{0.0744} & 0.1265 & 0.1938 & 0.4247 \\
 
\bottomrule
\end{tabular*}
\end{table}
\begin{table}[h]
\caption{Association error on proposal batches, mean $\pm$ sample standard deviation across three donor draws or orderings. Field and Row use identical trained weights. Each column uses balanced assignment. Lower is better.}
\label{tab:ablation}
\centering\small
\begin{tabular*}{\textwidth}{@{\extracolsep{\fill}}lrrrr@{}}
\toprule
Dataset & Flat & Visible & Row & Field\\
\midrule
Adult & 0.1236 $\pm$ 0.0089 & 0.0624 $\pm$ 0.0039 & 0.0675 $\pm$ 0.0056 & \textbf{0.0408} $\pm$ 0.0065 \\
Bank & 0.0890 $\pm$ 0.0061 & 0.0528 $\pm$ 0.0048 & 0.0534 $\pm$ 0.0030 & \textbf{0.0460} $\pm$ 0.0028 \\
Housing & 0.2470 $\pm$ 0.0121 & 0.0966 $\pm$ 0.0091 & 0.0876 $\pm$ 0.0169 & \textbf{0.0506} $\pm$ 0.0084 \\
Fraud & 0.0603 $\pm$ 0.0040 & 0.0572 $\pm$ 0.0029 & 0.0574 $\pm$ 0.0021 & \textbf{0.0563} $\pm$ 0.0032 \\
Fires & 0.1360 $\pm$ 0.0015 & 0.0591 $\pm$ 0.0058 & \textbf{0.0543} $\pm$ 0.0041 & 0.0602 $\pm$ 0.0066 \\
Heart & 0.1473 $\pm$ 0.0020 & 0.0697 $\pm$ 0.0065 & \textbf{0.0537} $\pm$ 0.0035 & 0.0577 $\pm$ 0.0044 \\
MAGIC & 0.2413 $\pm$ 0.0173 & 0.0480 $\pm$ 0.0036 & 0.0583 $\pm$ 0.0071 & \textbf{0.0369} $\pm$ 0.0011 \\
Shoppers & 0.1159 $\pm$ 0.0085 & 0.0682 $\pm$ 0.0028 & 0.0570 $\pm$ 0.0032 & \textbf{0.0435} $\pm$ 0.0047 \\
Penguins & 0.3107 $\pm$ 0.0039 & \textbf{0.0183} $\pm$ 0.0025 & 0.0236 $\pm$ 0.0009 & 0.0223 $\pm$ 0.0005 \\
Weather & 0.1538 $\pm$ 0.0136 & \textbf{0.0242} $\pm$ 0.0016 & 0.0319 $\pm$ 0.0014 & 0.0281 $\pm$ 0.0017 \\
\midrule Mean & 0.1625 & 0.0556 & 0.0545 & \textbf{0.0442} \\
 
\bottomrule
\end{tabular*}
\end{table}
\paragraph{Randomness and pairing.}
For the key comparison we use training subsets of size $\min(512,n)$ from seeds 17, 18 and 19, with permutation and smoothing streams initialized at 117, 118 and 119. When $n\le512$, these are random orderings of the entire training split. Each method follows its own trajectory after the first assignment, since earlier transfers change subsequent visible contexts. Flat keys retain structural missingness stratification where it applies. The two repeated evaluations in this section use different endpoints. Detector variation is conditional on one output table, while key variation is conditional on the trained network.

\clearpage
\section{Linear Prediction and Retraining Controls}
\label{app:controls}

\subsection{Linear predictive matching}
Let $Z_V$ be the design matrix for the visible fields, formed from the same transformed numerical scalars, one-hot discrete values and one-hot states as the Visible control. For each step, let $Y_j$ encode the next donor field using this same convention. We fit the coefficients and an unpenalized intercept by minimizing
\[
  \|Y_j-Z_V W-\mathbf 1 c^\top\|_F^2+\|W\|_F^2.
\]
The fitted output is a vector of scores. It need not be a normalized probability vector. We apply the same fitted map to the donor and request contexts. In the small-batch diagnostic we fit directly to the selected donor subset on each draw, while the frozen network was trained on the full training split. In the full comparison both methods have the same training pool. We retain preprocessing, smoothing, structural rules, final binary projection when applicable, and sample budgets. We use the main evaluation settings including all five detector draws.

\begin{table}[h]
\caption{Linear and neural field predictions under balanced assignment. Proposal error is computed against the sampled donors before screening. $Q$ and $G$ use final samples and real test rows. The last row weights datasets equally.}
\centering\small
\begin{tabular*}{.96\textwidth}{@{\extracolsep{\fill}}lrrrrrr@{}}
\toprule
&\multicolumn{2}{c}{Proposal error $\downarrow$}&\multicolumn{2}{c}{$Q\uparrow$}&\multicolumn{2}{c}{$G\downarrow$}\\
\cmidrule(lr){2-3}\cmidrule(lr){4-5}\cmidrule(lr){6-7}
Dataset & Linear & TabJEPA & Linear & TabJEPA & Linear & TabJEPA\\
\midrule
Adult & 0.0392 & 0.0408 & 0.9882 & 0.9892 & 0.0646 & 0.0154 \\
Bank & 0.0423 & 0.0460 & 0.9856 & 0.9843 & 0.0602 & 0.0265 \\
Housing & 0.0522 & 0.0506 & 0.9803 & 0.9842 & 0.2456 & 0.1039 \\
Fraud & 0.0569 & 0.0563 & 0.9897 & 0.9929 & 0.4927 & 0.1420 \\
Fires & 0.0310 & 0.0602 & 0.9402 & 0.9301 & 0.0704 & 0.0995 \\
Heart & 0.0489 & 0.0577 & 0.9361 & 0.9319 & 0.1051 & 0.1032 \\
MAGIC & 0.0581 & 0.0369 & 0.9817 & 0.9857 & 0.3702 & 0.0406 \\
Shoppers & 0.0570 & 0.0435 & 0.9810 & 0.9766 & 0.2294 & 0.0463 \\
Penguins & 0.0201 & 0.0223 & 0.9398 & 0.9239 & 0.0562 & 0.1176 \\
Weather & 0.0262 & 0.0281 & 0.9702 & 0.9676 & 0.0458 & 0.0496 \\
\midrule Mean & 0.0432 & 0.0442 & 0.9693 & 0.9666 & 0.1740 & 0.0744 \\
 
\bottomrule
\end{tabular*}
\end{table}

\subsection{Reduced-capacity loss ablation}
We selected the three tables with fewer than 512 training records. For each we trained two models per seed (42, 43, 44) on the archived split. The sole difference within a pair was the coefficient on $L_{\rm pred}$. Both models retain the teacher, reconstruction paths and validation selection. The compact architecture has width 48, four attention heads, two encoder layers and one predictor layer. We used batches of 64 for 30 epochs with cosine learning-rate decay after 3\% warmup and no early stopping. For each restored checkpoint we drew three full proposal batches using vector matching and seeds 117--119.

\begin{table}[h]
\caption{Mean association error against training donors, averaged across three proposals for each training seed. Each pair gives the result without and with the cosine loss. Lower is better.}
\centering\small
\begin{tabular*}{.88\textwidth}{@{\extracolsep{\fill}}lrrrrrr@{}}
\toprule
&\multicolumn{2}{c}{Seed 42}&\multicolumn{2}{c}{Seed 43}&\multicolumn{2}{c}{Seed 44}\\
\cmidrule(lr){2-3}\cmidrule(lr){4-5}\cmidrule(lr){6-7}
Dataset & Off & On & Off & On & Off & On\\
\midrule
Fires & .0665 & .0676 & .0640 & .0742 & .0762 & .0677\\
Heart & .0852 & .0866 & .0782 & .0785 & .0832 & .0803\\
Penguins & .0317 & .0298 & .0306 & .0299 & .0242 & .0300\\
\bottomrule
\end{tabular*}
\end{table}

\end{document}